\pdfoutput=1
\documentclass{article}

\usepackage[T1]{fontenc}
\usepackage{microtype}
\usepackage{graphicx}
\usepackage{subcaption}
\usepackage{booktabs}
\usepackage{placeins}
\usepackage{algorithm}
\usepackage{algorithmic}
\usepackage{multirow}
\usepackage{xcolor}
\usepackage{hyperref}

\usepackage[preprint]{icml2026}

\usepackage{amsmath}
\usepackage{amssymb}
\usepackage{mathtools}
\usepackage{amsthm}
\usepackage[capitalize,noabbrev]{cleveref}

\graphicspath{{_figures/}}
\newcommand{\method}{HiDraft}
\newcommand{\mshort}{HD}

\newcommand{\qwenb}{Qwen3.8-27B}
\newcommand{\qwenfn}{Qwen3.8-Flash-Next}
\newcommand{\inkling}{Inkling-2-Mini}
\newcommand{\qwenfour}{Qwen4-35B-A3B}
\newcommand{\glm}{GLM-5.3-Flash}
\newcommand{\eaglethree}{EAGLE-3}
\newcommand{\dflash}{DFlash}
\newcommand{\dflashtwo}{DFlash2}
\newcommand{\eaglefour}{EAGLE-4}
\newcommand{\dspark}{DSpark}

\newcommand{\acc}{\tau}
\newcommand{\win}{W}
\newcommand{\budget}{B}
\newcommand{\recent}{R}
\newcommand{\pagesize}{P}
\newcommand{\nq}{Q}
\newcommand{\Qset}{\mathcal{Q}}

\newcommand{\speedup}[1]{#1$\times$}

\icmltitlerunning{HiDraft: Long Context Speculative Decoding with Hierarchical Drafter KV}

\begin{document}

\twocolumn[
  \icmltitle{HiDraft: Long Context Speculative Decoding with Hierarchical Drafter KV}

  \icmlsetsymbol{equal}{*}

  \begin{icmlauthorlist}
    \icmlauthor{Po-Shen Chen}{equal,nycu}
    \icmlauthor{Brian J Chan}{equal,nycu,cornell}
    \icmlauthor{Chi-Chih Chang}{equal,cornell}
    \icmlauthor{Yahya Emara}{cornell} \\
    \icmlauthor{Hen-Hsen Huang}{ac}
    \icmlauthor{Mohamed Abdelfattah}{cornell}
    \icmlauthor{Kai-Chiang Wu}{nycu}
  \end{icmlauthorlist}

  \icmlaffiliation{cornell}{Cornell University}
  \icmlaffiliation{nycu}{National Yang Ming Chiao Tung University}
  \icmlaffiliation{ac}{Institute of Information Science, Academia Sinica}
  \icmlcorrespondingauthor{Kai-Chiang Wu}{kcw@cs.nycu.edu.tw}

  \icmlkeywords{Speculative Decoding, Long-Context Inference, KV Cache, LLM Serving}

  \vskip 0.3in
]

\printAffiliationsAndNotice{\icmlEqualContribution}

\begin{abstract}
Speculative decoding drafters have moved to sliding-window attention to bound their KV memory and drafting time at long context, but a window cannot read distant context, and acceptance length falls by up to 43\% at 256K tokens.
We present \method{}, a training-free, lossless method that gives a sliding-window drafter distant context at the memory and drafting time of its window.
In every verification pass, the target's attention selects the pages of distant context that the drafter reads, and a hierarchical drafter KV keeps unselected pages in host DRAM and fetches selected ones while verification runs.
Across eleven drafter--target pairs, \method{} decodes up to \speedup{2.6} faster than the sliding window, and it raises the mean speedup of \dflashtwo{} over the target from \speedup{2.82} to \speedup{4.04}.
It also enhances full-attention drafters at long context, making \dspark{} decode 45\% faster at 256K tokens.
In concurrent serving, \method{} supports \speedup{2.2} more requests than GPU-resident selection at a step latency close to the window's.
\ificmlshowauthors
Our code is available at \href{https://github.com/sharar-project/HiDraft}{https://github.com/sharar-project/HiDraft}.
\fi
\end{abstract}

\section{Introduction}
\label{sec:intro}

\begin{figure*}[t]
  \begin{minipage}[t]{\columnwidth}
    \vspace{0pt}\centering
    \includegraphics[width=\columnwidth]{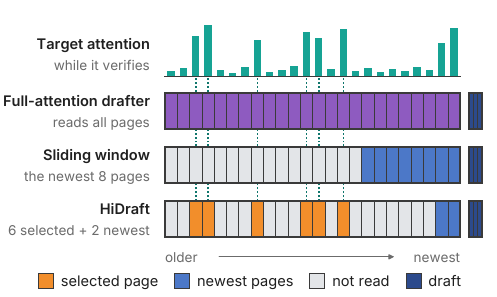}
    \caption{What a drafter reads to draft the next tokens (one cell is a 64-token page; the counts are illustrative). A full-attention drafter reads every page, at a cost that grows with the context (\cref{fig:draft_cost}). A sliding window reads only the newest pages and misses the far pages the target attends to. \method{} reads as many pages as the window: the newest ones plus those the target selects (\cref{fig:method}).}
    \label{fig:overview}
  \end{minipage}\hfill
  \begin{minipage}[t]{\columnwidth}
    \vspace{0pt}\centering
    \includegraphics[width=\columnwidth]{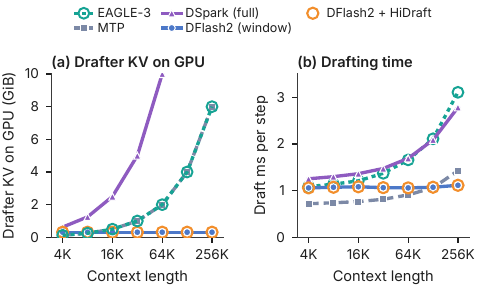}
    \caption{Full-attention drafter cost on \qwenb{} at eight concurrent requests. Both (a)~GPU drafter KV, capped at 10\,GiB with \dspark{} reaching 40\,GiB at 256K, and (b)~drafting time per step grow with context for \eaglethree{}, MTP, and \dspark{}, whereas 2K-window \dflashtwo{} and \dflashtwo{} + \method{} stay flat within the 2K budget.}
    \label{fig:draft_cost}
  \end{minipage}
\end{figure*}

Speculative decoding~\citep{leviathan2023fast,chen2023accelerating} has become a standard part of serving large language models, because it speeds up decoding without changing the output distribution.
A small \emph{drafter} proposes several tokens and the \emph{target} verifies them in one forward pass, so the speedup grows with the \emph{acceptance length} $\acc$, the number of accepted draft tokens plus the target's bonus token.
Successive drafters such as \eaglethree{}~\citep{li2025eagle3} and \dflash{}~\citep{chen2026dflash} have raised this acceptance length, but they were developed and trained at contexts of a few thousand tokens~\citep{yang2025longspec}, whereas the workloads these models now serve are long-horizon.
At these context lengths, the inference latency and KV memory footprint of full-attention drafters become non-negligible overheads (\cref{sec:background:window}).

\begin{figure*}[t]
  \centering
  \includegraphics[width=\textwidth]{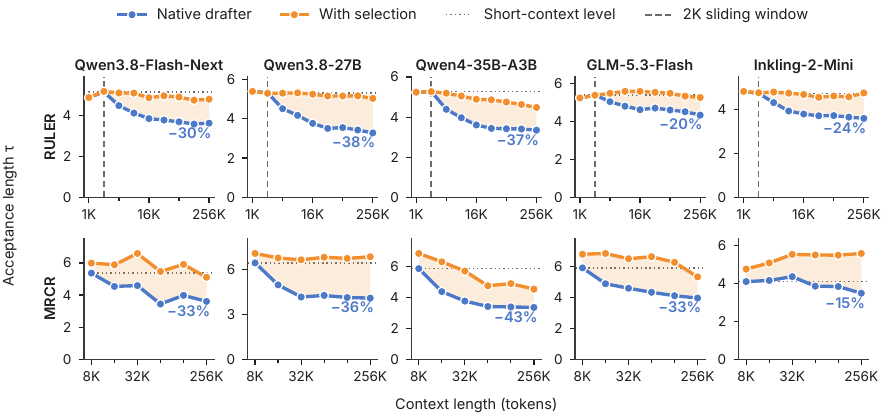}
  \caption{Acceptance length of \dflashtwo{} on five targets across context lengths on RULER (top) and MRCR (bottom). Blue curves show the native drafter with its 2K sliding window (dashed line, top row); percentages give its decline at 256K relative to the dotted reference level at 2K on RULER and 8K on MRCR. Orange curves show dynamic far-context selection within the same 2K read budget.}
  \label{fig:accept_drop}
\end{figure*}

To bound this cost, recent drafters such as \eaglefour{}~\citep{eagle2026eagle4}, \dflashtwo{}~\citep{inco2026dflash2}, and Windowed-MTP~\citep{valliappan2026windowedmtp} restrict attention to a \emph{sliding window} over the newest $\win$ tokens, keeping drafter memory and drafting time constant at any context length.
Sliding-window attention has become the standard drafter design for this reason, but it also means that the drafter cannot read anything older than its window (\cref{fig:overview}).
When the next tokens depend on an earlier part of the context, draft quality degrades, and the acceptance length drops (\cref{fig:accept_drop}).
Drafters at long context therefore face a trade-off between full attention, which is expensive, and a sliding window, which loses the far context that the acceptance length depends on.

We present \method{}, a training-free, lossless method for existing drafters that removes this trade-off, recovering long-context acceptance length at the memory and drafting cost of a sliding window.
It builds on the observation that a drafter does not need to read more context, only the right part of it, and that the target already identifies this part, because it attends over the whole context in every verification pass.
\method{} therefore keeps the drafter's context budget and changes what fills it (\cref{fig:overview}).
The drafter reads a short local window of its newest tokens, and the rest of the budget holds fixed-size \emph{pages} of older context, namely those that receive the most attention from the target's newest queries, selected again at every speculation round and re-positioned directly before the local window so that every distance the drafter sees stays within its trained range.

Selecting from the whole context would bring back the memory cost of a full-attention drafter if the drafter's KV stayed on the GPU, so we design the selection together with the serving system (\cref{sec:method:system}).
We compute the scores from the target's queries and keys, which verification already caches, so only the selected pages of the drafter's KV need to be on the GPU, and we offload the rest to host DRAM behind a small paged pool.
We extract the scoring signal from a middle layer of the target so that page scores are ready partway through verification, allowing the scan and asynchronous page fetch to finish while the remaining layers run.
\method{} thus keeps GPU memory small and bounded and achieves near-window per-step latency (\cref{sec:exp:system}).

Our contributions are as follows:
\begin{itemize}
  \setlength{\itemsep}{1pt}\setlength{\parskip}{0pt}\setlength{\topsep}{2pt}
  \item We propose \method{}, a training-free, lossless method that gives a sliding-window drafter far context at the GPU memory cost and near the step time of its window by letting the target choose the pages it reads and fetching their KV from host DRAM while verification runs.
  \item Implemented in SGLang~\citep{zheng2023sglang} across \dflashtwo{}, \dspark{}, and MTP heads on four targets, \method{} accelerates all eleven pairs, decoding up to \speedup{2.6} faster than their sliding window. On full-attention drafters, it decodes 45\% faster than \dspark{} on \qwenfn{} at 256K and restores \speedup{1.54}--\speedup{1.80} speedups on \eaglethree{} up to 128K.
  \item Our algorithm--system co-design enables scalable concurrent serving: on \qwenfn{} with \dflashtwo{}, middle-layer scoring and verification-overlapped host offloading support \speedup{2.2} more requests than GPU-resident selection at near-window step latency, delivering up to \speedup{2.3} higher throughput than a sliding window.
\end{itemize}

\section{Background and Motivation}
\label{sec:background}

An autoregressive language model ordinarily generates one token per decoding step. In speculative decoding, a cheaper drafter proposes several tokens and the target verifies them in one pass, which preserves the target's output distribution~\citep{leviathan2023fast,chen2023accelerating}.
The longer the prefix the target accepts, the more tokens it can commit in that pass. Decoding speeds up when drafting and verifying those tokens together takes less time than generating them one at a time.

\subsection{Why Drafters Shift to Sliding Windows}
\label{sec:background:window}

A \emph{full-attention} drafter keeps keys and values (KV) for the entire prefix on the GPU, alongside the target's own cache. As a request grows, the drafter must store more KV entries and read more of them on each draft step.
For eight concurrent \qwenb{} requests at 256K tokens each, full-attention \dspark{}~\citep{cheng2026dspark} requires 40\,GiB of drafter KV alone, \speedup{64} its footprint at 4K. Its draft steps take \speedup{2.22} longer (\cref{fig:draft_cost}).
To bound this overhead, several drafter families, such as \eaglefour{}~\citep{eagle2026eagle4}, Windowed-MTP~\citep{valliappan2026windowedmtp}, and \dflashtwo{}~\citep{inco2026dflash2}, use \emph{sliding windows}~\citep{beltagy2020longformer,jiang2023mistral}.
Once the window fills, each new token displaces an old one, so the cache size and the number of entries read per query stay fixed. In the same sweep, \dflashtwo{}'s 2K window uses 0.31\,GiB of drafter KV throughout, and its draft time at 256K is \speedup{1.05} its 4K value.

\subsection{Limitations of Sliding Windows}
\label{sec:background:drop}

Bounding drafter memory and latency with a sliding window comes at the cost of draft quality at long context. While a short window suffices when the next tokens depend only on recent text, long-context generation frequently relies on information introduced tens of thousands of tokens earlier. Once that relevant context leaves the drafter's 2K window, the drafter must guess tokens that the full-context target can still attend to directly, causing early rejections and lower acceptance length.

\Cref{fig:accept_drop} tracks acceptance length as context grows on two retrieval benchmarks. Across five targets, native \dflashtwo{} drafters lose 20--38\% of their acceptance length from 2K to 256K on RULER~\citep{hsieh2024ruler}, and 15--43\% from 8K to 256K on MRCR~\citep{vodrahalli2024michelangelo,openai2025mrcr}.

\begin{figure*}[t]
  \centering
  \includegraphics[width=\textwidth]{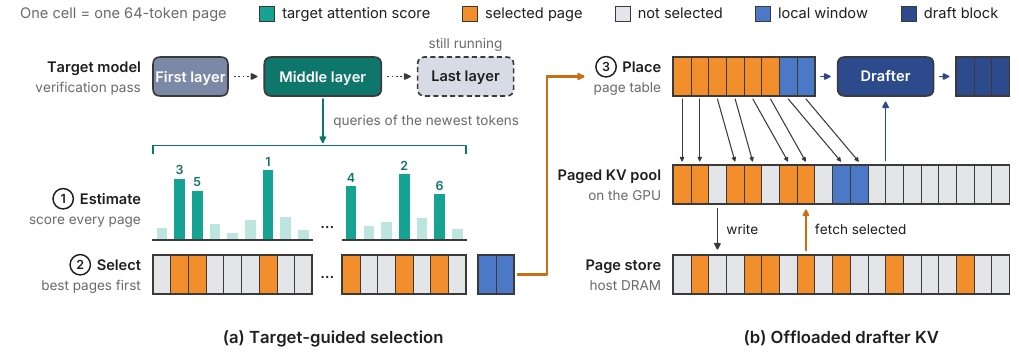}
  \caption{Overview of \method{} in one decoding step. (a)~During verification, target queries at the middle scoring layer rank every page by attention score in stage~1, and the top pages fill the far budget in stage~2. (b)~In stage~3, the selected pages and local window populate the page table through which the drafter reads a fixed GPU paged KV pool, while the remaining pages reside in a host-DRAM page store and are fetched asynchronously when selected.}
  \label{fig:method}
\end{figure*}

The sliding window thus saves GPU memory by discarding older context that is critical for sustaining high acceptance length. On 256K-token MRCR prompts for \qwenfour{}~\citep{qwen2026qwen4}, replacing part of the recent window with target-selected pages raises acceptance length from 3.37 to 4.55, recovering 47\% of the drop within the same read budget.
\method{} breaks this trade-off by recovering long-context acceptance length at a fixed GPU memory budget while keeping per-step overhead low enough to sustain high decoding speedups.

\section{\method{}}
\label{sec:method}

\method{} recovers long-context acceptance length while keeping the GPU memory and drafting cost of a sliding window (\cref{fig:method}).
Target-guided page selection (\cref{sec:method:select}) decides which far context fills the drafter's fixed context budget.
A hierarchical drafter KV (\cref{sec:method:system}) keeps the KV of unselected context off the GPU and overlaps the selection with verification, removing the memory and time that selecting from the whole context would cost.
\method{} leaves the drafter's weights and the verification rule untouched, so it is training-free and lossless, and it requires only rotary position embeddings in the drafter and keys cached for the whole context at one target layer.

\subsection{Target-Guided Page Selection}
\label{sec:method:select}

Every drafter has a \emph{context budget} $\budget$, the number of tokens it reads before its \emph{draft block}, the tokens it proposes in one pass.
For a sliding window of $\win$ tokens, $\budget = \win - 1$, since the block's first position completes the window; for other drafters it is a chosen parameter.
\method{} keeps this budget and splits it (\cref{fig:overview}).
The newest $\recent$ tokens remain as the \emph{local window}, and the other $\budget - \recent$ slots, the \emph{far budget}, hold \emph{pages} of far context, i.e., context older than the local window.
A page is a run of $\pagesize$ consecutive tokens, the unit in which serving engines already manage KV memory~\citep{kwon2023vllm}.

\textbf{Scoring pages with target attention.}
The target attends over the whole context in every verification pass, so its attention shows which far pages the next tokens depend on.
\method{} therefore selects the pages anew in every pass, for the draft that follows.
We take the middle one of the target's full-attention layers as the \emph{scoring layer} and collect, over all heads, the queries of the last $\nq$ committed tokens, denoted $\Qset$.
Let $a_{q,j}$ be the attention weight that query $q$ places on token $j$ at this layer.
A single scan against the layer's cached keys assigns every far page $b$ the score
\begin{equation}
  s_b \;=\; \sum_{q \in \Qset} \; \sum_{j \in b} a_{q,j} ,
  \label{eq:score}
\end{equation}
the attention mass that the target's newest tokens place on page $b$ (stage~1 in \cref{fig:method}a).
Pages are then taken in decreasing order of score until the far budget is filled (stage~2).
Scoring at the middle layer rather than the last costs no acceptance length (\cref{tab:ablation}) and leaves the rest of the verification pass to act on the scores (\cref{sec:method:system}).

\textbf{Re-positioning selected pages.}\label{sec:method:rerope}
Selected pages may lie hundreds of thousands of tokens away, far outside the relative distances the drafter was trained on.
\method{} therefore assigns positions by slot rather than by origin.
The next draft pass reads the drafter's own KV of the selected pages in their original order, followed by the local window and the draft block (stage~3), and the $i$-th token it reads takes position $i$.
Tokens inside a page keep their mutual distances, and every distance the drafter sees stays within its trained range.
To make this free at run time, we cache the drafter's keys without rotary embedding and apply each slot's rotation inside the attention kernel~\citep{ye2025flashinfer}, so a cached page can be read at any slot without being copied.

\begin{figure}[t!]
  \centering
  \includegraphics[width=\columnwidth]{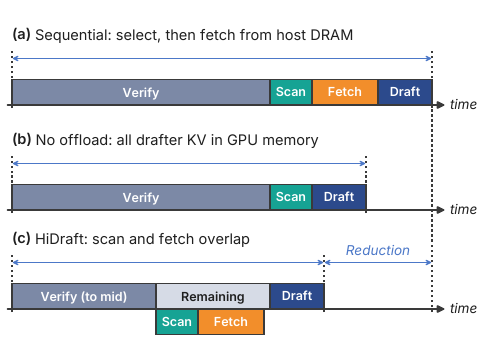}
  \caption{Schedule from a verification pass to the next draft (schematic, not to scale). (a)~Scoring after the pass waits for the scan and the fetch. (b)~Keeping all drafter KV on the GPU avoids the fetch. (c)~\method{} runs the scan and the fetch while the remaining layers verify.}
  \label{fig:timeline}
\end{figure}

\subsection{Hierarchical Drafter KV}
\label{sec:method:system}

Selection as described so far would cost the memory and time that the sliding window saves.
Kept on the GPU, the drafter's KV for the whole context scales with context length like that of a full-attention drafter (\cref{fig:draft_cost}a), crowding out the target's KV cache, while selection adds latency before every draft.
We remove both costs by designing the selection rule together with the serving system.

\begin{figure*}[t]
  \centering
  \includegraphics[width=\textwidth]{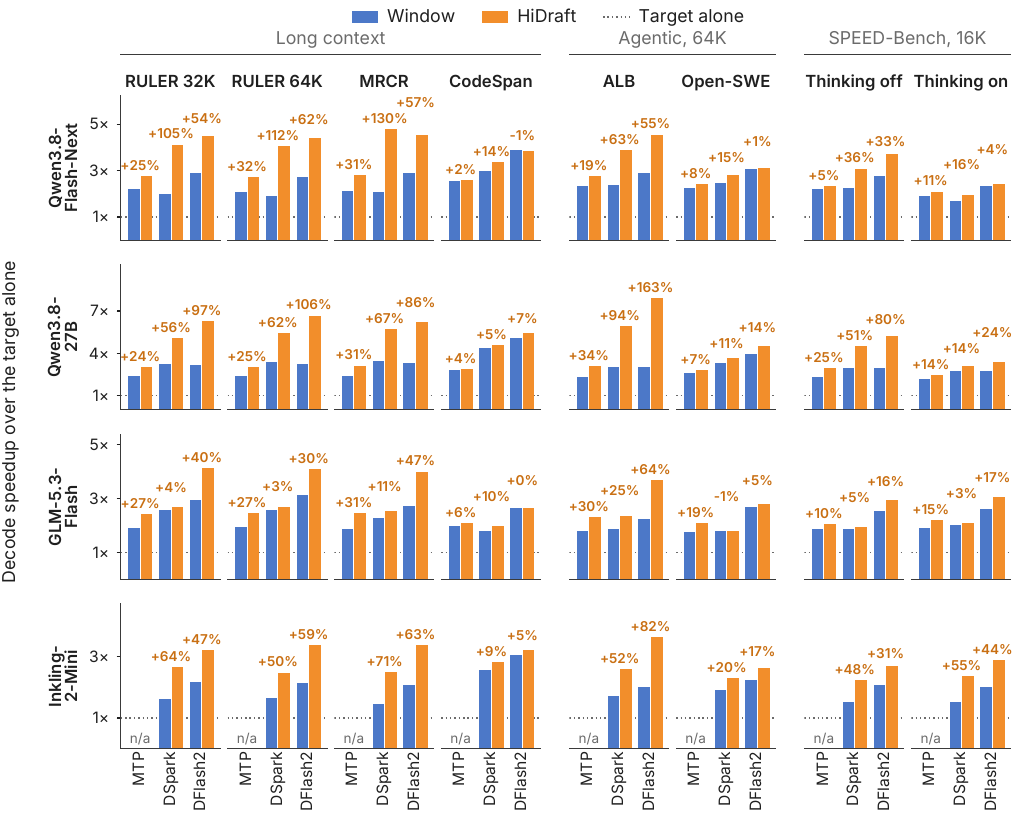}
  \caption{Decode speedup over the target alone: each drafter with its 2K window (blue) and with \method{} (orange; label: its gain). Each row has its own y-axis. \inkling{}: ``DSpark'' is its built-in drafter; no MTP head (n/a).}
  \label{fig:grid}
\end{figure*}

\textbf{Two-tier drafter KV.}
Unlike a sliding-window drafter, which can discard KV outside its window, dynamic selection may revisit any earlier page and must retain the drafter's KV for the whole context.
Only the local window and the currently selected pages need to be on the GPU, however, since scoring uses the target's keys rather than the drafter's.
We therefore keep the drafter's KV in a two-tier hierarchy (\cref{fig:method}b).
The lower tier is a \emph{page store} off the GPU, in host DRAM, to which every page of drafter KV is written in the background as it is produced.
The upper tier is a small \emph{paged KV pool} on the GPU that holds only the local window and the currently selected pages.
The drafter's attention reads the pool in place through a per-request page table, so a new selection updates table entries and never moves KV inside the pool.
Thus, drafter GPU memory no longer scales with context length: the pool is sized by the number of concurrent requests, while only the page store grows (\cref{sec:exp:system}).

\textbf{Overlapping selection with verification.}
Because \method{} scores at a middle layer, the key scan and the asynchronous fetching of any selected pages not yet in the pool begin as soon as that layer finishes and overlap with the remaining target layers (\cref{fig:timeline}c).
Drafting therefore does not stall after verification, as it does when scoring waits for the last layer (\cref{fig:timeline}a,b; \cref{sec:exp:system}).

\section{Experiments}
\label{sec:exp}

\subsection{Setup}
\label{sec:exp:setup}

\textbf{Platform.}
We implement \method{} within SGLang~\citep{zheng2023sglang}, offloading drafter KV to host DRAM.
Runs use one NVIDIA H100 GPU, except \qwenfn{} on two H100s with tensor parallelism and \glm{} on two NVIDIA GB200 GPUs.

\textbf{Models and drafters.}
We evaluate four target models. \qwenb{}, \qwenfn{}~\citep{qwen2026qwen38,qwen2026qwen38next}, and \glm{}~\citep{glm2026flash} each have three drafters: \dflashtwo{}~\citep{inco2026dflash2}, \dspark{}~\citep{cheng2026dspark}, and the target's own MTP head. \inkling{}~\citep{inkling2026mini} has two: \dflashtwo{} and the \dspark{}-style drafter built into the target (\cref{app:models}).
Every drafter is evaluated with a 2,048-token sliding window.
\method{} uses the same budget with page size $\pagesize{=}64$, local window $\recent{=}512$, and $\nq{=}8$ target queries.
Draft lengths follow each drafter's default (\cref{tab:models}), and decoding is greedy.

\textbf{Datasets and metrics.}
We evaluate across long-context retrieval with RULER~\citep{hsieh2024ruler}, RULER~v2~\citep{hsieh2025rulerv2}, MRCR~\citep{vodrahalli2024michelangelo,openai2025mrcr}, CodeSpan~\citep{he2026longspark}, and LongProc~\citep{ye2025longproc}; agentic traces with AgentLongBench (ALB;~\citealp{fang2026agentlongbench}) and Open-SWE-Traces~\citep{ahmad2026openswetraces}; and general workloads with SPEED-Bench~\citep{nvidia2026speedbench}.
Dataset details appear in \cref{app:grid}.
We report acceptance length $\acc$ and decode speedup over the target alone at batch size~1 unless noted.

\subsection{Speedups on Windowed Drafters}
\label{sec:exp:speed}

\begin{table}[t]
  \centering
  \caption{Mean decode speedup over the target alone ($\times$) on the eight datasets: window (Win.) and \method{} (+\mshort{}). \inkling{}: built-in drafter under \dspark{}.}
  \label{tab:summary}
  \small
  \setlength{\tabcolsep}{3.4pt}
  \begin{tabular}{lcccccc}
    \toprule
    & \multicolumn{2}{c}{MTP head} & \multicolumn{2}{c}{\dspark{}} & \multicolumn{2}{c}{\dflashtwo{}} \\
    \cmidrule(lr){2-3} \cmidrule(lr){4-5} \cmidrule(lr){6-7}
    Target & Win. & +\mshort{} & Win. & +\mshort{} & Win. & +\mshort{} \\
    \midrule
    \qwenb{}     & 2.43 & 2.92 & 3.32 & 4.76 & 3.44 & 5.72 \\
    \qwenfn{}    & 2.21 & 2.57 & 2.22 & 3.52 & 2.94 & 3.88 \\
    \glm{}       & 1.87 & 2.26 & 2.10 & 2.26 & 2.69 & 3.42 \\
    \inkling{}   & --- & --- & 1.74 & 2.49 & 2.21 & 3.12 \\
    \midrule
    Mean         & 2.17 & 2.58 & 2.35 & 3.26 & 2.82 & 4.04 \\
    \bottomrule
  \end{tabular}
\end{table}

\textbf{Gains across drafters and targets.}
\method{} accelerates all eleven drafter--target pairs in \cref{tab:summary}, raising mean decode speedup over the target alone from \speedup{2.47} to \speedup{3.36} and matching or outperforming the 2K sliding window across nearly every evaluation in \cref{fig:grid}.
Every drafter family benefits: \dflashtwo{} rises from \speedup{2.82} to \speedup{4.04} on average, \dspark{} rises from \speedup{2.35} to \speedup{3.26}, and lightweight MTP heads improve from \speedup{2.17} to \speedup{2.58}.

\textbf{Gains across workloads and context lengths.}
In \cref{fig:grid}, speedups track how strongly a workload depends on distant context.
On retrieval and aggregation benchmarks such as RULER~v2, MRCR, and AgentLongBench, \dflashtwo{} on \qwenb{} climbs from \speedup{3.01}--\speedup{3.34} to \speedup{6.22}--\speedup{7.90}, up to 163\% faster than the sliding window, while \dspark{} nearly doubles its speedup on \qwenb{}.
Long coding and repository traces in Open-SWE-Traces and CodeSpan also see consistent gains, whereas shorter-horizon tasks in SPEED-Bench improve modestly because most relevant context already lies within the 2K window.
Finally, the advantage widens with prompt length: moving from RULER~v2 32K to 64K increases \method{}'s relative gain as the fixed sliding window covers a smaller fraction of the prompt.

\subsection{Speedups on Full-Attention Drafters}
\label{sec:exp:generality}

\begin{figure}[t!]
  \centering
  \includegraphics[width=\columnwidth]{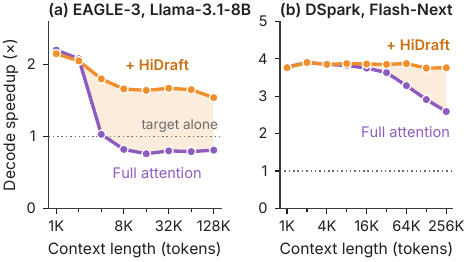}
  \caption{Decode speedup over the target alone of two full-attention drafters, as released and with \method{}, against context length on RULER: (a)~\eaglethree{} on Llama-3.1-8B and (b)~\dspark{} on \qwenfn{}.}
  \label{fig:full_attention}
\end{figure}

Full attention is the natural reference for a windowed drafter, but its speedup does not always hold as the context grows.
We further evaluate \method{} as a drop-in replacement for full attention across two drafters (\cref{fig:full_attention}).

\textbf{A short-trained drafter.}
Up to 2K tokens the \eaglethree{} drafter of Llama-3.1-8B~\citep{grattafiori2024llama3} accepts the same 2.8 to 2.9 tokens per step with and without \method{}.
Beyond that, the native drafter collapses to barely more than one token per step, and from 8K on it makes decoding \emph{slower} than the target alone, at \speedup{0.76} to \speedup{0.82} (\cref{fig:full_attention}a), because its seven chained draft passes cost more than the accepted tokens save.
SpecExtend~\citep{cha2025specextend} reported the same collapse for this drafter at 16K tokens and repaired it with GPU-resident target-guided selection.
With \method{}, \eaglethree{} accepts 1.99 to 2.51 tokens and decodes \speedup{1.54} to \speedup{1.80} faster than the target at every length from 4K to 128K, about twice the speed of the native drafter from 8K on.

\textbf{A long-context drafter.}
The \dspark{} drafter of \qwenfn{} does not collapse: up to 16K tokens it decodes \speedup{3.75} to \speedup{3.90} faster than the target, and \method{} matches it within 3\% (\cref{fig:full_attention}b).
Beyond 16K, its acceptance length falls from 5.39 to 4.03 at 256K, and its speedup drops to \speedup{2.59}, matching the 2K window's \speedup{2.53}.
\method{} holds its acceptance length at 5.43 through 256K and decodes \speedup{3.75} to \speedup{3.87} faster than the target from 32K to 256K, 18\% faster than full attention at 64K and 45\% at 256K, while its drafter KV on the GPU no longer grows with the context.

\begin{table}[h!]
  \centering
  \caption{Step latency (ms, $\downarrow$) on LongProc across concurrent requests $N$ (\qwenfn{}, \dflashtwo{}). All selection variants achieve $\acc{\approx}7.1$, vs.\ $4.3$ for the sliding window.}
  \label{tab:serving_steps}
  \small
  \setlength{\tabcolsep}{4.0pt}
  \begin{tabular}{lrrrrr}
    \toprule
    Method & $N{=}1$ & $N{=}8$ & $N{=}18$ & $N{=}24$ & $N{=}32$ \\
    \midrule
    \dflashtwo{} (window) & 9.9 & 18.7 & 28.1 & 32.5 & 39.1 \\
    \midrule
    \textbf{\method{}}    & 9.9 & 18.9 & 29.0 & 34.0 & 41.8 \\
    \quad w/o offload     & 9.8 & 18.9 & 28.6 & OOM & OOM \\
    \quad w/o overlap     & 10.0 & 19.9 & 33.1 & 41.3 & 52.2 \\
    \bottomrule
  \end{tabular}
\end{table}

\subsection{System Cost and Concurrent Serving}
\label{sec:exp:system}

\begin{figure}[t]
  \centering
  \includegraphics[width=\columnwidth]{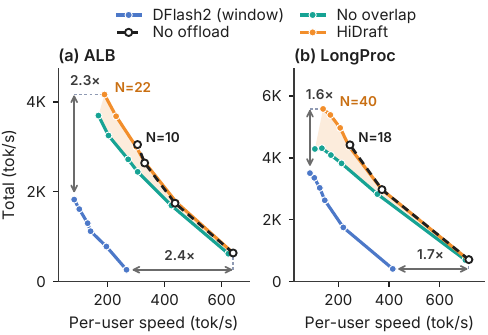}
  \caption{Serving Pareto frontiers of \dflashtwo{} on \qwenfn{} across concurrent requests $N$ on (a)~ALB and (b)~LongProc, with shading marking the overlap gain.}
  \label{fig:serving_pareto_fp8kv}
\end{figure}

\textbf{Throughput and concurrency.}
On \qwenfn{} with \dflashtwo{} (\cref{fig:serving_pareto_fp8kv}), existing baselines trade concurrency for acceptance length.
GPU-resident selection (No offload) achieves high acceptance length but runs out of memory past $N{=}10$ on ALB and $N{=}18$ on LongProc, where its curve ends.
Stock \dflashtwo{} (2K window) scales to $N{=}22$ and $N{=}40$ at far lower acceptance length (\cref{tab:serving_steps}).
Offloading unselected drafter KV to host DRAM eliminates this trade-off.
Relative to stock \dflashtwo{}, \method{} matches concurrency while delivering \speedup{2.3} higher peak throughput on ALB and \speedup{1.6} on LongProc at the largest $N$ (vertical arrows), alongside \speedup{2.4} and \speedup{1.7} higher single-request speed at $N{=}1$ (horizontal arrows).
Relative to GPU-resident selection (No offload), \method{} serves \speedup{2.2} more concurrent requests on the same GPUs, boosting peak throughput by 36\% on ALB and 26\% on LongProc.

\begin{figure}[t]
  \centering
  \includegraphics[width=\columnwidth]{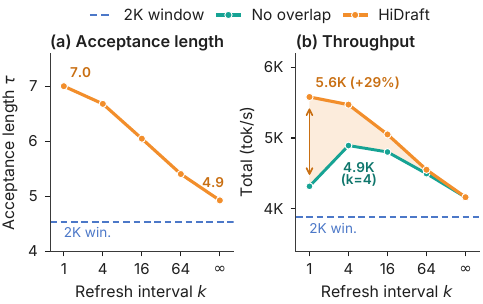}
  \caption{Selection refresh interval $k$ on LongProc at $N{=}40$ (\qwenfn{}, \dflashtwo{}) up to static selection without refresh at $k{=}\infty$: (a)~acceptance length $\acc$ and (b)~total throughput.}
  \label{fig:refresh_cadence}
\end{figure}

\textbf{Hiding offload latency via overlap.}
Overlapping page selection and host-DRAM fetches with the remaining target layers keeps \method{}'s step latency close to stock \dflashtwo{} at every $N$, from 9.9\,ms for both at $N{=}1$ to 41.8 vs.\ 39.1\,ms at $N{=}32$ (\cref{tab:serving_steps}).
Through $N{=}18$, \method{} also stays within 0.4\,ms of No offload.
Without overlap (No overlap), step latency at $N{=}32$ rises to 52.2\,ms; hiding this overhead yields 13\% higher peak throughput on ALB and 30\% on LongProc (shaded band in \cref{fig:serving_pareto_fp8kv}).

\textbf{Refresh frequency vs.\ overlap.}
Refreshing less often~\citep{tsur2026rift} cannot substitute for overlap (\cref{fig:refresh_cadence}).
Acceptance length drops as the refresh interval $k$ grows, from 7.0 at $k{=}1$ to 4.9 without refresh, close to the 4.5 of the 2K window (\cref{fig:refresh_cadence}a).
No overlap is slowest at $k{=}1$ due to fetch stalls and peaks at $k{=}4$, where acceptance length has already decayed (\cref{fig:refresh_cadence}b).
With overlap, \method{} is fastest at $k{=}1$, delivering 29\% higher throughput than No overlap at $k{=}1$ and 14\% above No overlap's best interval.

\subsection{Page Selection Ablation}
\label{sec:exp:ablation}

\begin{table}[t]
  \centering
  \caption{Page selection ablation (\qwenb{}, \dflashtwo{}): acceptance length $\acc$. RULER pools 32K and 64K; ALB: AgentLongBench.}
  \label{tab:ablation}
  \small
  \setlength{\tabcolsep}{2.6pt}
  \begin{tabular}{lrrrr}
    \toprule
    Method & MRCR & RULER & ALB & All \\
    \midrule
    \dflashtwo{} (window)                 & 4.77 & 4.49 & 4.20 & 4.47 \\
    \midrule
    \textbf{\method{}} (middle layer 35)  & \textbf{9.11} & \textbf{9.40} & \textbf{10.88} & \textbf{9.73} \\
    \enspace w/o target scoring (random)     & 4.40 & 4.41 & 4.81 & 4.53 \\
    \enspace w/o per-step refresh (prefill)  & 4.89 & 5.16 & 4.33 & 4.79 \\
    \enspace w/o re-positioning (orig. pos.) & 5.05 & 4.87 & 6.70 & 5.40 \\
    \midrule
    \enspace scoring layer: first (3)        & 8.60 & 8.10 & 7.66 & 8.09 \\
    \enspace scoring layer: last (63)        & 9.21 & 9.32 & 10.90 & 9.74 \\
    \bottomrule
  \end{tabular}
\end{table}

\textbf{Selection and re-positioning.}
\Cref{tab:ablation} isolates each component of \method{} across MRCR, RULER, and ALB.
Replacing target-guided scoring with random pages reduces $\acc$ from 9.73 to 4.53, matching the 4.47 sliding-window baseline.
Consistent with \cref{fig:refresh_cadence}a, freezing selection after prefill drops $\acc$ to 4.79 across all three benchmarks.
Assigning positions by origin rather than by slot degrades $\acc$ to 5.40 (\cref{sec:method:select}), as relative distances fall outside the drafter's trained range.

\textbf{Scoring signal.}
Extracting attention scores from the first full-attention layer, layer~3, lowers $\acc$ to 8.09.
Scoring at middle layer~35 reaches 9.73, matching final layer~63 at 9.74 while leaving the remaining verification layers to overlap scoring and page fetches.

\section{Related Work}
\label{sec:related}

\textbf{Sparse self-speculative decoding.}
One paradigm for long-context speculative decoding tackles target KV-cache bandwidth by having the target model draft over a sparse subset of its own KV cache~\citep{sun2024triforce,sadhukhan2024magicdec}.
These self-speculative methods select target KV via a static streaming window~\citep{sadhukhan2024magicdec}, hierarchical retrieval paired with a tiny draft model~\citep{sun2024triforce}, or verification-guided sparse attention~\citep{zhao2025sparsespec,yue2026vegas}.
Because drafting still executes the target model's full weights, its per-token cost remains high.
Moreover, as modern targets adopt hybrid architectures with mostly linear or recurrent layers~\citep{valliappan2026windowedmtp}, target KV-cache reads take a smaller share of step time, so sparsifying attention alone no longer delivers competitive draft speedup against lightweight standalone drafters.

\textbf{Standalone drafters.}
Another popular paradigm avoids executing target weights during drafting by using lightweight standalone drafters~\citep{li2025eagle3,chen2026dflash,cheng2026dspark}.
Classically, these drafters are built with full attention and come with a separate drafter KV cache whose memory footprint and attention cost grow linearly with context length (\cref{fig:draft_cost}).
To bound this drafter KV cache, recent drafters such as \dflashtwo{}~\citep{inco2026dflash2} and \eaglefour{}~\citep{eagle2026eagle4} train with a sliding attention window, while Windowed-MTP~\citep{valliappan2026windowedmtp} caps an existing MTP head's drafter KV cache using a training-free sink-and-window policy.
However, windowed drafters cannot read past their local window (\cref{fig:accept_drop}).
As an alternative trained architecture, DFly2~\citep{liu2026dfly2} avoids a separate drafter KV cache by directly reusing the target's KV cache and sparse token indices, but this ties the drafter to targets with native DeepSeek Sparse Attention (DSA) and requires training a new drafter per target.
Close to our work, SpecExtend~\citep{cha2025specextend} and RIFT~\citep{tsur2026rift} recover far context without requiring retraining by periodically selecting from the drafter's KV cache, but keep it on the GPU and select on the critical path.
\method{} co-designs selection with hierarchical KV management, offloading unselected drafter KV to host DRAM and overlapping page fetches with verification.
It serves \speedup{2.2} more concurrent requests than GPU-resident selection while refreshing the selection at every step to sustain acceptance length (\cref{sec:exp:system}), and applies to existing full-attention and windowed drafters alike.

\textbf{Sparse attention and tiered KV.}
Sparse attention and KV tiering have been developed primarily for the target's KV cache.
Eviction~\citep{zhang2023h2o,li2024snapkv} and query-aware sparse attention~\citep{tang2024quest,xiao2024infllm,liu2024retrievalattention,sun2024shadowkv} let the target attend over part of its KV cache, trading output quality for speed.
Serving systems manage target KV with GPU paging~\citep{kwon2023vllm}, tier target KV across requests~\citep{liu2024cachegen,sglang2025hicache,gao2024cachedattention,chen2025impress}, or stream full offloaded target KV during verification~\citep{li2026specstream}.
Within a request, sparse selectors and prefetchers~\citep{tang2024quest,sun2024shadowkv,lee2024infinigen,xie2026hisparse} must decide which target KV entries to read before the target attends, relying on estimates such as key bounds, chunk landmarks, or speculated queries.
\method{} tiers the drafter's KV cache instead.
Exact target attention at one layer scores the drafter's pages directly, the remaining target layers hide the fetch, and a missed page costs only acceptance length.

\section{Conclusion}
\label{sec:conclusion}

\method{} decouples a drafter's training context from its serving context.
In every verification pass, the target identifies which far pages the next tokens depend on; \method{} hands those pages to the drafter inside its trained range and moves the rest of its KV off the GPU.
Existing drafters thus serve contexts through 256K tokens at the GPU memory of a 2K window without retraining (\cref{fig:full_attention}), decoding up to \speedup{2.6} faster than their sliding window (\cref{fig:grid}).
Realizing these gains requires serving-engine support for paged drafter KV and overlapped fetches (\cref{sec:method:system}), pointing toward co-designed speculative decoding and hierarchical KV systems.

\section*{Impact Statement}

This paper presents work whose goal is to make the inference of large language models faster and cheaper without changing their outputs.
There are many potential societal consequences of more efficient inference, none of which we feel must be specifically highlighted here.

\bibliography{references}
\bibliographystyle{icml2026}

\newpage
\appendix
\onecolumn
\FloatBarrier
\section{Experiment Details}
\label{app:grid}

\Cref{tab:datasets} lists the prompt sets used across our evaluations; every method reads the same prompts with greedy decoding (batch size~1 unless noted), and each repository name links to its source.

\begin{table}[h]
  \centering
  \caption{Evaluation prompt sets, repositories, and context lengths.}
  \label{tab:datasets}
  \small
  \setlength{\tabcolsep}{8pt}
  \begin{tabular}{lll}
    \toprule
    Benchmark & Repository & Context \\
    \midrule
    RULER~v2 & \href{https://github.com/NVIDIA-NeMo/Skills}{\ttfamily NVIDIA-NeMo/Skills} & 32K, 64K \\
    RULER & \href{https://github.com/NVIDIA/RULER}{\ttfamily NVIDIA/RULER} & 1K--256K \\
    MRCR & \href{https://huggingface.co/datasets/openai/mrcr}{\ttfamily openai/mrcr} & 8K--256K \\
    CodeSpan & \href{https://huggingface.co/datasets/Hehy/CodeSpan}{\ttfamily Hehy/CodeSpan} & 68K--72K \\
    AgentLongBench & \href{https://huggingface.co/datasets/ign1s/AgentLongBench}{\ttfamily ign1s/AgentLongBench} & 47K--122K \\
    Open-SWE-Traces & \href{https://huggingface.co/datasets/nvidia/Open-SWE-Traces}{\ttfamily nvidia/Open-SWE-Traces} & 41K--62K \\
    SPEED-Bench & \href{https://huggingface.co/datasets/nvidia/SPEED-Bench}{\ttfamily nvidia/SPEED-Bench} & $\sim$17K \\
    LongProc & \href{https://huggingface.co/datasets/PrincetonPLI/LongProc}{\ttfamily PrincetonPLI/LongProc} & $\sim$49K \\
    \bottomrule
  \end{tabular}
\end{table}

\FloatBarrier
\section{Models}
\label{app:models}

\Cref{tab:models} lists the target models and drafters evaluated in \cref{sec:exp}; each public repository name links to its page on Hugging Face. \Cref{fig:accept_drop} additionally evaluates \qwenfour{}~\citep{qwen2026qwen4} with \dflashtwo{}.

\begin{table}[h]
  \centering
  \caption{Served target models and drafters in \cref{sec:exp}, their Hugging Face repositories, target scoring layer, and drafted tokens per step $d$.}
  \label{tab:models}
  \small
  \begin{tabular}{lllcr}
    \toprule
    Target & Model & Hugging Face repository & Scoring layer & $d$ \\
    \midrule
    \qwenb{} & target & \href{https://huggingface.co/RadixArk/Qwen3.8-27B-NVFP4}{\ttfamily RadixArk/Qwen3.8-27B-NVFP4} & 35 / 64 & \\
             & MTP head & (built-in head) & & 3 \\
             & \dspark{} & \href{https://huggingface.co/RadixArk/Qwen3.8-27B-DSpark}{\ttfamily RadixArk/Qwen3.8-27B-DSpark} & & 7 \\
             & \dflashtwo{} & \href{https://huggingface.co/incoai/Qwen3.8-27B-DFlash2}{\ttfamily incoai/Qwen3.8-27B-DFlash2} & & 15 \\
    \midrule
    \qwenfn{} & target & \href{https://huggingface.co/RadixArk/Qwen3.8-Flash-Next-NVFP4}{\ttfamily RadixArk/Qwen3.8-Flash-Next-NVFP4} & 27 / 48 & \\
              & MTP head & (built-in head) & & 3 \\
              & \dspark{} & \href{https://huggingface.co/shadowpa0327/Qwen3.8-Flash-Next-DSpark}{\ttfamily shadowpa0327/Qwen3.8-Flash-Next-DSpark} & & 7 \\
              & \dflashtwo{} & \href{https://huggingface.co/incoai/Qwen3.8-Flash-Next-DFlash2}{\ttfamily incoai/Qwen3.8-Flash-Next-DFlash2} & & 7 \\
    \midrule
    \glm{} & target & \href{https://huggingface.co/nvidia/GLM-5.3-Flash-NVFP4}{\ttfamily nvidia/GLM-5.3-Flash-NVFP4} & 23 / 45 & \\
           & MTP head & (built-in head) & & 3 \\
           & \dspark{} & \href{https://huggingface.co/RedHatAI/GLM-5.3-Flash-speculator.dspark}{\ttfamily RedHatAI/GLM-5.3-Flash-speculator.dspark} & & 8 \\
           & \dflashtwo{} & \href{https://huggingface.co/incoai/GLM-5.3-Flash-DFlash2}{\ttfamily incoai/GLM-5.3-Flash-DFlash2} & & 7 \\
    \midrule
    \inkling{} & target & \href{https://huggingface.co/thinkingmachines/Inkling-2-Mini}{\ttfamily thinkingmachines/Inkling-2-Mini} & 29 / 48 & \\
               & Built-in & (built-in drafter) & & 7 \\
               & \dflashtwo{} & \href{https://huggingface.co/incoai/Inkling-2-Mini-DFlash2}{\ttfamily incoai/Inkling-2-Mini-DFlash2} & & 7 \\
    \midrule
    Llama-3.1-8B & target & \href{https://huggingface.co/meta-llama/Llama-3.1-8B-Instruct}{\ttfamily meta-llama/Llama-3.1-8B-Instruct} & 16 / 32 & \\
                 & \eaglethree{} & \href{https://huggingface.co/lmsys/sglang-EAGLE3-LLaMA3.1-Instruct-8B}{\ttfamily lmsys/sglang-EAGLE3-LLaMA3.1-Instruct-8B} & & 7 \\
    \bottomrule
  \end{tabular}
\end{table}

\end{document}